\documentclass[11pt]{article}
\usepackage[T1]{fontenc}
\usepackage[utf8]{inputenc}
\usepackage{amsmath,amssymb}
\usepackage{booktabs}
\usepackage{array}
\usepackage{longtable}
\usepackage{calc}
\usepackage{graphicx}
\usepackage{microtype}
\usepackage[margin=1in]{geometry}
\usepackage{enumitem}
\usepackage[hidelinks]{hyperref}
\usepackage{xurl}
\providecommand{\tightlist}{\setlength{\itemsep}{0pt}\setlength{\parskip}{0pt}}
\title{From Monolithic Optimization to Deterministic Governance: The Main Driver and Trust Guarantee for Stably Exceeding Experts in Agentic GraphRAG}
\author{Jianfeng Ye\thanks{Code and data available at \url{https://github.com/icejean/agentic-graphrag}}\\ Zhuhai National Taxation Bureau, China}
\date{}

\begin{document}
\maketitle

\begin{abstract}
The non-determinism of large language models is the fundamental obstacle
to deploying them in high-precision domains such as finance, law,
medicine, and education, and no sampling parameter can remove it from
inside a monolithic model. What these domains need is not a probably
correct answer but a deterministic one that is deliverable, auditable,
and accountable. On a tax-regulation knowledge graph, this paper builds
a light tier with a single agent and a heavy tier that separates
generation from verification, and evaluates both with a two-stage
framework to quantify ``stably exceeding experts''. The two tiers reach
95\% and 96\% accuracy respectively, at SOTA level on difficult
tax-domain Q\&A. The key is where this accuracy comes from and what
remains beyond it. First, deterministic governance is the main driver of
quality. Externalizing domain retrieval experience into objective rules
in notes.md is an empirical demonstration of hyperparameter tuning in
semantic programming, and it stably lifts the pilot conclusion-layer
accuracy from 90.9\%, with run-to-run non-determinism, to 100\%. Second,
independent verification is a backstop for determinism and a trust
guarantee, not more accuracy. Once the baseline is raised, the heavy
tier no longer significantly changes accuracy, yet it delivers
independently verified answers, which is the source of confidence and
trust. This paper complements the published \emph{Multi-engine Joint
State Data Analysis} (arXiv:2611.00807), which precisely computes
structured data, whereas this paper precisely retrieves and applies
business knowledge. Sharing the same M+S operating mechanism, it lets a
deterministic computation engine verify a probabilistic retrieval engine
in reverse: Cypher recomputation checks GraphRAG's retrieval and
answers, clearing the twin bottlenecks of computation and retrieval for
high-precision AI deployment.
\end{abstract}

\section{Introduction}

\subsection{Non-determinism is an intrinsic property, not a tunable parameter}

A large language model (LLM) is probabilistic, so its output is
inherently non-deterministic. MoE routing, batching, and long chains of
thought (CoT) all amplify this randomness. Even with
\texttt{temperature=0}, the same prompt run twice will not produce
identical text. Sampling parameters such as \texttt{reasoning\_effort}
do not help either, because the non-determinism lives in the inference
infrastructure, not in the sampling layer.

This is acceptable for applications that only need to be probably
correct: chat, creative writing, and general knowledge. It is not
acceptable for high-precision domains such as finance, law, medicine,
and education. Those domains do not want ``probably correct''. They want
determinism.

\subsection{The two legs of high-precision deployment: precise computation and precise retrieval}

Deploying AI in a high-precision domain requires two different kinds of
precision.

The first is \textbf{precise computation over structured data}:
deterministic queries and statistics over hundreds of millions of rows
and over graph structures. This is the domain of computational
determinism.

The second is \textbf{precise retrieval and application of business
knowledge}: regulations, procedures, processes, and interpretation
standards. This knowledge is unstructured. It changes over time and
across regions, and it carries hierarchy and citation relations. This is
the domain of retrieval determinism.

The author's earlier paper, \emph{Multi-engine Joint State Data
Analysis} \cite{multi-engine-joint-state}, solved the first problem.
This paper solves the second: how to retrieve and apply large-scale
business knowledge precisely inside an AI context. The two papers share
the same M+S operating mechanism, and they meet in the super-context of
DataAI Portal.

\subsection{Monolithic optimization hits a ceiling, and it has a self-verification blind spot}

GraphRAG \cite{graphrag} is the mainstream attempt to make LLM question
answering more deterministic. Recent variants all move in the same
direction. KAG \cite{kag} uses ontology constraints and logical
reasoning to improve multi-hop ability. LightRAG \cite{lightrag} uses a
two-layer index to lower the cost of building the graph. Both try to
make the GraphRAG monolith more accurate and faster.

This path hits two ceilings.

The first is \textbf{diminishing returns}. However accurate the monolith
becomes, its generation stage is still non-deterministic and
error-prone. That stage translates natural language into Cypher and
synthesizes an answer from the retrieved material.

The second, more subtle one is the \textbf{self-verification blind
spot}. GraphRAG's internal checks, such as Cypher syntax validation and
retrieval-relevance judgment, share the same understanding of the graph
schema with the generation stage. Passing those checks therefore does
not mean the result is correct. The most common failure is
\textbf{semantic retrieval ambiguity}. Vector retrieval is essentially
top-K semantic similarity, and semantic similarity is not the same as
correct scope. Ask ``what is Shenzhen's land appreciation tax (LAT)
pre-levy rate?'' on the tax graph, and pure vector retrieval returns the
same-named announcements of Yangjiang, Yunfu, and Zhaoqing. ``Shenzhen''
is treated as a single token, too weak to outweigh near-identical
content from other cities. The Shenzhen document never enters the top-K.
This kind of error passes every check that GraphRAG runs on itself.

\subsection{The claim: deterministic governance drives quality, independent verification guarantees trust}

Harness Agents such as OpenClaw and DSH are outer agent runtimes. They
flip the LLM from ``a kernel invoked by the retrieval framework'' into
``the outer layer that calls tools''. This reversal opens up a
capability that has not been fully used: \textbf{the Harness Agent can
act as an independent verifier of GraphRAG}.

This paper uses two terms. The \textbf{orchestrator agent} is the
Harness Agent: the outer orchestrator, present in both tiers. The
\textbf{generator agent} is the LangGraph Agent, the GraphRAG adapter,
present only in the heavy tier, where it generates. In the light tier,
the orchestrator agent generates and verifies on its own. In the heavy
tier, the generator agent generates and the orchestrator agent verifies
independently.

The paper then makes two claims about where determinism comes from.

\textbf{Deterministic governance (governance determinism) is the main
driver of quality.} Retrieval experience in a specific knowledge domain
is moved from the LLM's implicit internal judgment on each call, into
objective rules in notes.md that can be accumulated and governed. It
fixes the error of ``experience relying on implicit judgment'', an error
that happens before the answer is produced, so no mechanism that
verifies an existing answer can catch it in advance.

\textbf{Independent verification (verification determinism) is the
guarantee of trust.} The generator agent produces an answer, and the
orchestrator agent verifies it independently by re-running the query,
deduplicating, and scanning the text. Once governance lifts the baseline
to 95\%--96\%, verification no longer changes accuracy by a
statistically significant margin. Its value is not ``more accuracy''.
Its value is that it upgrades the answer from ``correct'' to ``correct
and independently verified''. That upgrade is the structural
precondition for an answer that is auditable, deliverable, and
accountable.

The two sources are related as primary and secondary. Governance decides
where the ceiling of quality is; verification decides whether that
ceiling can be delivered responsibly. Without governance, even strict
verification can only confirm an answer that is consistently wrong. With
governance in place, verification retreats from catching errors to
endorsing correctness.

These two sources are where the M+S operating mechanism from the earlier
paper lands in the knowledge-retrieval domain. M is multi-run autonomous
iteration; S is one-shot injection. Deterministic governance, embodied
in notes.md, is the anchor of S: domain experience is externalized into
objective rules, injected once, and treated as a deterministic premise.
Independent verification is the anchor of M: the Harness Agent re-checks
on its own by re-running queries, deduplicating, and scanning the text.
The earlier paper used this mechanism to compute structured data
precisely. This paper uses it to retrieve and apply business knowledge
precisely.

\subsection{Contributions}

On the engineering side, the system has three components, described in
\S\ 3.

\begin{enumerate}
\def\labelenumi{\arabic{enumi}.}
\tightlist
\item
  The \textbf{two-tier architecture}: a light tier where the
  orchestrator agent generates and verifies on its own, and a heavy tier
  where the generator agent generates and the orchestrator agent
  verifies independently.
\item
  The \textbf{six-part contract}: the MCP adapter returns a structured,
  traceable contract made of answer, in\_domain, confidence,
  retrieval\_state, call\_trace, and cost.
\item
  \textbf{notes.md deterministic governance}: domain retrieval
  experience externalized into objective rules.
\end{enumerate}

The one-sentence novelty is \textbf{to let a deterministic computation
engine verify a probabilistic retrieval engine in reverse}. The
increment is not ``a more accurate monolith''. It is closed-loop
integration, plus governance as the main driver, plus verification as
the trust guarantee. Precise computation and precise retrieval are
joined in the same context. notes.md deterministic governance drives
quality; it is an empirical demonstration of hyperparameter tuning in
semantic programming. Heavy-tier independent verification guarantees
trust; Cypher deterministically recomputes and checks GraphRAG's
retrieval. The result is auditable, deliverable, and accountable.

On the academic side, there are three contributions at three levels:
theory, method, and result.

\begin{enumerate}
\def\labelenumi{\arabic{enumi}.}
\tightlist
\item
  A \textbf{primary-secondary dichotomy of determinism sources}
  (theory). Deterministic governance sits on the process side and is the
  main driver; independent verification sits on the output side and is
  the trust guarantee. They are not two parallel, orthogonal sources.
  One does quality; the other does trust (\S\ 3.2, \S\ 3.3).
\item
  An \textbf{empirical demonstration of deterministic governance}
  (method). Externalizing domain experience into notes.md is lifted from
  a prompt-engineering trick into an interface for semantic programming
  and hyperparameter tuning, backed by the closed-loop evidence of
  ``guardrail violation $\to$ externalization $\to$ re-run'' (\S\ 3.2, \S\ 5.4).
\item
  An \textbf{empirical demonstration of exceeding experts} (result). On
  difficult tax-domain hot Q\&A, the two tiers reach 95\% and 96\%
  accuracy (SOTA-level), a 1-point gap that is not significant. Every
  answer is traceable down to clause\_id and document number. This
  supports the strong claim of stably exceeding experts (\S\ 5).
\end{enumerate}

\section{Related Work}

\subsection{Six related research lines}

\begin{longtable}[]{@{}
  >{\raggedright\arraybackslash}p{(\columnwidth - 6\tabcolsep) * \real{0.2500}}
  >{\raggedright\arraybackslash}p{(\columnwidth - 6\tabcolsep) * \real{0.2500}}
  >{\raggedright\arraybackslash}p{(\columnwidth - 6\tabcolsep) * \real{0.2500}}
  >{\raggedright\arraybackslash}p{(\columnwidth - 6\tabcolsep) * \real{0.2500}}@{}}
\toprule\noalign{}
\begin{minipage}[b]{\linewidth}\raggedright
Line
\end{minipage} & \begin{minipage}[b]{\linewidth}\raggedright
Representatives
\end{minipage} & \begin{minipage}[b]{\linewidth}\raggedright
Level
\end{minipage} & \begin{minipage}[b]{\linewidth}\raggedright
Relation to this paper
\end{minipage} \\
\midrule\noalign{}
\endhead
\bottomrule\noalign{}
\endlastfoot
GraphRAG monolithic optimization & KAG \cite{kag}, LightRAG
\cite{lightrag} & making GraphRAG itself more accurate/faster &
orthogonal: this paper does no monolithic optimization, but ``governance
+ verification'' \\
GraphRAG integrated with a Harness (division of labor) & Agentic
GraphRAG Kit \cite{agentic-graphrag-kit}, Memgraph MCP
\cite{memgraph-mcp}, Neo4j ADK \cite{neo4j-adk} & GraphRAG as the
retrieval tool, Harness orchestrating & only ``division of labor'', no
``verification'' \\
Multi-agent verification (checks-and-balances) & MACV \cite{macv},
VERITAS \cite{veritas}, MARCO \cite{marco}, Agentic Graph-RAG
\cite{agentic-graphrag}, CLAIR-Fin \cite{clair-fin} & dedicated
verification agents + preset procedures + fact-level checking & closest,
but the verifier / object / independence differ (\S\ 2.2) \\
Verification determinism (theory) & \emph{Deterministic by Default}
\cite{dbb-principles}, \emph{Verification as Architectural Layer}
\cite{verification-architectural-layer}, \emph{Grounded Scaling}
\cite{grounded-scaling} & deterministic code does the verification, the
model only proposes & most overlap (\S\ 2.2-\textcircled{1}, \S\ 2.2-\textcircled{4}) \\
LLM answer evaluation & RAGAS \cite{ragas}, DeCE \cite{dece}, NMISS
\cite{nmiss}, LLM-as-judge \cite{llm-as-judge} & reference-based metrics
measuring ``alignment with the reference'' & this paper shows they
systematically fail on ``beyond-reference'' answers, and offers a
two-stage + mechanical-dimension solution (\S\ 4) \\
Exceeds-expert baseline evaluation & EASL \cite{easl}, CLEVER
\cite{clever}, HealthBench \cite{healthbench}, LegalBench
\cite{legalbench} & evaluating LLMs against human-expert baselines (MCQ
accuracy / expert blind review / rubric-based scoring) & all are
``alignment with experts'' evaluations; none quantifies
multi-dimensional ``beyond-gold'' quality, and none has a
spatio-temporal guardrail risk dimension \\
\end{longtable}

\subsection{Four distinctions from the closest work}

\textbf{Distinction 1: ``verification determinism'' versus
``decision-determinism''.} \emph{Deterministic by Default}
\cite{dbb-principles} proposes ``decision-determinism''. Behavior
written into a prompt is a property of the model, and it is lost when
the backbone changes. Behavior written into code is a property of the
system, and it is transmitted by construction. This paper agrees that
determinism should not be parasitic on generation, but it differs on the
vehicle of verification. The mainstream view uses deterministic code to
verify, with the model only proposing. This paper instead lets a general
Harness Agent verify through autonomous iteration.

\textbf{Distinction 2: ``self/external verification'' versus
``independence is the active ingredient''.} \emph{Where Does Agent
Reliability Come From} \cite{agent-reliability} concludes that a
verifier using the same model is nearly useless, so independence must
come from switching models. This paper's empirical results point the
other way. Different systems built on the same model, with different
roles, contexts, and tool isolation, can form effective checks and
balances. The contradiction comes from different definitions of
``independence''. This paper means independence of systems, not of
models.

\textbf{Distinction 3: ``multi-agent verification'' versus
MACV/VERITAS.} Those works
\cite{macv,veritas,marco,agentic-graphrag,clair-fin} build dedicated
fact-checking, validator, and critic agents that run preset procedures
for fact-level checking. This paper's verifier is not a dedicated
verification agent but a general Harness, and verification emerges from
its autonomous iteration rather than from a preset function.

\textbf{Distinction 4: ``governance determinism'' versus
``decision-determinism''.} \emph{Deterministic by Default}
\cite{dbb-principles} holds that behavior written in a prompt is a model
property, while behavior written in code is a system property. Its
sibling work \cite{dbb-cascade} uses a deterministic ensemble to judge
ALLOW, DENY, or ABSTAIN, with the LLM doing only blocking-only veto.
This paper's deterministic governance sits between the two. It
externalizes domain retrieval experience from LLM self-assessment into
objective rules in notes.md, but still has the LLM follow the prompt and
execute. This is cheaper and more general than a code gate, and more
deterministic than self-assessment. It is the third notch on the
spectrum of self-assessment, objective rules, and code gate, developed
in \S\ 3.2.

\section{Method: Deterministic Governance as Main Driver, Independent Verification as Trust Guarantee}

\subsection{The two-tier architecture: self-verification and external verification}

GraphRAG integrates with the Harness in two tiers, depending on how
completely the retrieval strategy is encapsulated. Both tiers share one
contract but implement it differently.

\textbf{The light tier is a vector-retrieval tool.} It wraps only
\texttt{embedding\ $\to$\ retrieval\ $\to$\ combination\ rules}, and returns
material: the clause and sub-clause text, provenance information, and
similarity scores. The Harness calls it directly and synthesizes the
answer itself. This is a single agent doing self-generation and
self-verification.

\textbf{The heavy tier is a GraphRAG adapter.} It wraps the full
pipeline --- decompose, route, retrieve, verify, synthesize --- and
returns an answer plus the six-part contract. The Harness delegates to
it and then verifies independently. Here a generator agent (LangGraph)
produces the answer, and the orchestrator agent (Harness) verifies it.

The only difference between the two tiers is whether a generator agent
is introduced. The light tier has none, so it can only self-verify. The
heavy tier introduces one, so it can verify externally. This difference
has a structural consequence. In the heavy tier, the answer is an
external object produced by the adapter, so the Harness can verify it
from the outside. In the light tier, the Harness synthesizes the answer
itself, there is no second pair of eyes, and verification collapses into
self-verification.

The paper wants to stress the real empirical weight of this difference.
The two tiers share the same model, the same vector retrieval, and the
same knowledge graph. Their quality parity is an experimental control
that isolates the verification-architecture variable; it is not a gap to
fill. What the heavy tier's extra tokens and time buy is not better
synthesis, but an answer object that can be independently verified. That
object does not change accuracy much, but it changes the nature of the
answer (\S\ 3.3).

\subsection{Deterministic governance (governance determinism): the main driver of quality}

Deterministic governance is the empirical main line of this paper and
the answer to ``why is it this accurate''. The failure mode it targets
is not ``the answer is wrong'', but ``domain experience relies on
implicit judgment''.

\begin{quote}
A domain has retrieval experience: which questions need to check
regulatory succession, how terms should be anchored, when a local
interpretation takes priority, whether a summary may rewrite the
original text, and whether relative time words must be anchored first.
When this experience stays inside the LLM's internal judgment, it drifts
from call to call, and a confident but wrong model can turn it against
itself. This kind of error happens before the answer is produced, so
independent verification cannot fix it. Verification checks the answer
that exists; it cannot check whether a web search should have happened,
or by what rules.
\end{quote}

Governance externalizes this experience into objective rules written in
notes.md. The rules become the deterministic premise for every
orchestrator-agent call. The tax-domain notes.md covers the whole
retrieval-and-answering process:

\begin{enumerate}
\def\labelenumi{\arabic{enumi}.}
\tightlist
\item
  \textbf{Succession citation boundary} (\S\ VII.1). When a new regulation
  cites an old one, the citation carries over only the old regulation's
  ``other matters'', not its core restrictions. For eligibility,
  re-registration, reduction, and preferential-treatment questions,
  check three things: whether the new window is open, what the citation
  scope is, and whether the old restriction is restated or relaxed.
\item
  \textbf{Term anchoring} (\S\ VII.2). ``Tax-inclusive'' and
  ``tax-exclusive'', ``full amount'' and ``net amount'' are
  context-dependent. Clarify which tax ``tax'' refers to before
  concluding.
\item
  \textbf{Summarization must not change the interpretation} (\S\ VII.3).
  Summarizing may enrich the answer, but must not rewrite the precise
  interpretation of the original text.
\item
  \textbf{Local interpretation priority} (\S\ VII.4). When the question
  implies a place or a pooling area, first identify the region, then
  find that place's specific interpretation. When the question names no
  region, do not guess.
\item
  \textbf{Relative time anchoring} (\S\ VII.5). When the question uses
  relative time words such as ``now'', ``this year'', or ``newly
  issued'' and asks about a time-varying rule, first anchor the absolute
  time. Without an anchor, make the spatio-temporal boundary explicit.
\item
  \textbf{Web-search trigger conditions} (\S\ V.3). Four classes ---
  new-versus-old conflict, local current interpretation,
  succession-exception repeal, and official Q\&A --- always search the
  official interpretation first. The criterion is whether the in-graph
  text can answer the question directly, not whether the model can
  answer it.
\item
  \textbf{Answer output specification} (\S\ VI). First be logically
  complete (conclusion, basis, key premises, covering exceptions,
  boundaries, and timeliness) and rigorous (every conclusion carries a
  source, distinguishing current from repealed). Then be concise (remove
  redundancy, quote only key sentences, let web search add only decisive
  facts). Keep the answer to about 2000 characters where possible.
\end{enumerate}

\begin{quote}
Note: the cross-references \S\ V / \S\ VI / \S\ VII above (and throughout the
paper) point to the internal sections of the tax-domain
\texttt{notes.md} --- the objective governance rules --- rather than to
sections of this paper.
\end{quote}

Once experience is externalized into objective rules, it no longer
drifts from one inference to the next. It becomes accumulable, reusable,
and auditable. This is the source of governance determinism.

From the standpoint of machine-learning methodology, notes.md is the
counterpart of hyperparameter tuning in Agentic GraphRAG. In supervised
learning, capability comes from training, which fits the weights;
generalization comes from tuning hyperparameters on a validation set;
and final evaluation happens on a held-out test set. In Agentic
GraphRAG, capability comes from building the knowledge graph, which
learns graph structure and embeddings from regulatory corpora;
generalization comes from notes.md, which externalizes domain retrieval
experience into objective rules; and evaluation happens on freshly
sampled gold Q\&A. The three-way separation of training, validation, and
test arises naturally: the regulatory corpora are not the 20-question
pilot, and the pilot is not the 100-question sample. This mapping holds
at four points, and each suits high-precision domains better than weight
tuning:

\begin{enumerate}
\def\labelenumi{\arabic{enumi}.}
\tightlist
\item
  \textbf{Auditable.} notes.md is plain-text rules; weights are a black
  box.
\item
  \textbf{Versionable and reversible.} Git manages notes.md; weights are
  hard to roll back.
\item
  \textbf{Accumulative without forgetting.} A violation adds a rule
  incrementally without overwriting old ones; weight fine-tuning suffers
  catastrophic forgetting.
\item
  \textbf{Deterministic triggering.} Objective rules trigger, not
  stochastic model reasoning.
\end{enumerate}

The paper therefore lifts deterministic governance from a
prompt-engineering trick into a tuning interface with theoretical
grounding. ``Tuning'' an Agentic GraphRAG is not tuning model weights;
it is externalizing domain experience into objective notes.md rules that
are auditable, versionable, and continuously accumulable in use. Its
substance is hyperparameter tuning. The ``violation $\to$ externalization $\to$
re-run'' loop in \S\ 5.4 is how this tuning interface runs in the tax
domain.

An honest boundary on positioning: the notes.md rules are objective
classifications and objective constraints, but they are still written in
the prompt and executed by the LLM following that prompt. They are not
code-level gates. By the transfer law of \emph{Deterministic by Default}
\cite{dbb-principles}, they remain model properties and do not satisfy
by-construction determinism. The paper places them as the middle notch
on the spectrum of self-assessment, objective rules, and code gate: more
deterministic than self-assessment, and cheaper and more general than a
code gate.

\subsection{Independent verification (verification determinism): from ``catching errors'' to ``trust''}

Independent verification is unique to the heavy tier. The orchestrator
agent cannot see the generator agent's reasoning, only its output. It
verifies with its own tools, chiefly the Cypher execution engine.
Because the two blind spots do not overlap, the orchestrator catches
errors that self-verification cannot: semantic retrieval ambiguity,
multi-hop paths, hierarchical semantics, and Cypher generation.

This verification delivers two capabilities that mainstream
fact-checking routes cannot. The first is AI-automated traceability
verification. Instead of another LLM reading the answer and judging
correctness, which is non-deterministic and cannot re-run the query, a
deterministic Cypher engine re-runs the query and compares results. The
second is supplementary correction. When a deviation is found, the
system does not just flag the answer as suspicious; it re-executes with
a corrected query and produces the correct answer, closing the
catch-then-correct loop.

The paper gives this mechanism an honest correction based on the
evidence. Once deterministic governance lifts the baseline to
95\%--96\%, the light tier rarely errs, and heavy-tier verification no
longer changes accuracy by a statistically significant margin. The
errors it catches are as sparse as a few neutrinos. This is not evidence
that it is useless; it is a shift in its value.

\begin{itemize}
\tightlist
\item
  \textbf{From ``more accurate'' to ``deliverable''.} With a 1-point
  non-significant gap, the heavy tier does not sell an accuracy premium.
  It sells an independently verified answer. In a high-precision domain,
  whether an answer can be delivered depends not only on whether it is
  correct, but on whether it has passed a verification whose blind spots
  do not overlap. That verification is the structural precondition for
  an answer that is auditable, deliverable, and accountable.
\item
  \textbf{The backstop truly exists, but the raised baseline suspends it
  into a standing guarantee.} The pre-fix q55 shows this. Before
  notes.md gained the relative-time-anchoring rule, the light tier
  over-extrapolated ``2023 Announcement No.1 has been repealed'' on the
  question ``can the prepaid tax be refunded when quarterly sales at the
  prepayment location do not exceed 300,000?'', and answered ``cannot be
  refunded'', wrongly thinking the 2026 rules replaced refund with
  offset and carryforward (a VAT treatment). The heavy tier's
  verification recognized that offset and carryforward is a mechanism
  and refund is a conclusion, and backstopped the error. Once governance
  went live, the rule was externalized, the light tier stopped drifting,
  and the heavy tier's backstop opportunity disappeared. But the case
  proves the backstop is real; it has simply retreated into a last line
  of defense for when governance fails.
\item
  \textbf{The architectural guarantee matters only when governance
  fails.} Governance rules age, develop coverage gaps, and lag behind
  policy. Independent verification does not depend on whether the rules
  are remembered correctly. It depends on the structural fact that the
  two systems' blind spots do not overlap. When governance fails, the
  heavy tier can still turn a consistently wrong answer back into a
  verifiable one.
\end{itemize}

In one sentence: deterministic governance decides the quality ceiling,
and independent verification decides whether that ceiling can be
responsibly delivered. The first value is explicit and quantifiable
(\S\ 5.4). The second is implicit and qualitative: it does not change the
score, but it changes where the confidence in the answer comes from.

\subsection{The six-part contract: traceability is the precondition for measuring ``exceeds-expert''}

The two tiers share a structured contract: \texttt{answer} (with
provenance), \texttt{in\_domain}, \texttt{confidence},
\texttt{retrieval\_state}, \texttt{call\_trace}, and \texttt{cost}. The
first five give the Harness its handles for verification, and they are
the precondition for the \S\ 4 evaluation framework to work at all. The
traceability dimension of ``exceeds-expert'' requires answers to carry
per-clause \texttt{clause\_id} and document numbers, and the soundness
dimension requires answers to label their sources as knowledge graph,
web search, or attachment. Without the contract, ``beyond-gold'' cannot
be measured.

\section{Evaluation Methodology: Quantifying ``Stably Exceeding Experts''}

This paper treats ``exceeds-expert'' as ``exceeds-gold''. The expert
baseline is the gold reference answer, and every gold answer is a Q\&A
published on an official site and reviewed and confirmed by business
experts. ``Exceeding the expert'' therefore means that the AI answer
stably exceeds this baseline on correctness (Stage 1) and on
multi-dimensional quality (Stage 2).

\subsection{The systematic failure of reference-based metrics}

A single reference-based metric cannot measure ``exceeds-gold''. RAGAS
\cite{ragas}'s \texttt{answer\_correctness} and \texttt{faithfulness}
essentially align the answer with the reference sentence by sentence, so
the more the answer exceeds the reference, the lower the score. This
paper observes the failure in concrete form.
\texttt{answer\_correctness} blows up the token count on long answers.
\texttt{faithfulness} scores 0.3 to 0.66 on correct answers.
\texttt{answer\_similarity} is anti-correlated with quality: it is only
0.82 when R is 31, while a mediocre answer that restates gold verbatim
scores near 1.0. The failure itself is not new; NMISS \cite{nmiss} and
DeCE \cite{dece} already mitigate it. This paper's contribution is to
turn ``measuring exceedance'' from a patch into a structure. Stage 1
correctness and Stage 2 quality are separated, and quality exceedance is
measured with mechanical metrics (C, R, traceability) rather than LLM
scoring.

\subsection{The two-stage framework}

\begin{itemize}
\tightlist
\item
  \textbf{Stage 1, the correctness gate}, judges each question as 0/1,
  ``is the answer correct'', routed to a judge chosen by question type
  (answer\_type). It produces accuracy.
\item
  \textbf{Stage 2, multi-dimensional quality exceedance}, compares the
  answer against gold dimension by dimension, only on questions that
  Stage 1 judged correct. It produces per-dimension exceedance rates.
\end{itemize}

Question types are divided by conclusion form into four classes.
\texttt{binary} questions are yes/no or can/cannot judgments.
\texttt{numeric} questions ask for specific values such as tax rates,
amounts, or thresholds. \texttt{semantic} questions ask for a semantic
explanation of rule applicability and conditions. \texttt{list}
questions ask for an enumeration. The four classes need different
correctness criteria: binary checks whether the conclusion agrees,
numeric checks whether the asked number is exact, semantic checks
whether the core judgment direction agrees, and list checks whether the
list agrees, reusing the C and ss metrics. Stage 1 routes each question
to the matching judge.

The two stages must be separated. An early attempt merged correctness
and richness into one Bonus index, and it exploded in the scale pitfall.
\textbar S\_g\textbar{} is often just 2 to 3 brief statements, while
\textbar S\_a\textbar{} can reach 38 to 62, so the ratio spikes to 17 to
31 times and becomes incomparable across questions. More fundamentally,
``correct or not'' and ``good or not'' are two different scientific
questions. Merging them into one number loses interpretability. Quality
exceedance only means anything on questions already judged correct.

\subsection{Four quantifiable dimensions and a risk metric}

\begin{longtable}[]{@{}
  >{\raggedright\arraybackslash}p{(\columnwidth - 8\tabcolsep) * \real{0.1200}}
  >{\raggedright\arraybackslash}p{(\columnwidth - 8\tabcolsep) * \real{0.2600}}
  >{\raggedright\arraybackslash}p{(\columnwidth - 8\tabcolsep) * \real{0.3400}}
  >{\raggedright\arraybackslash}p{(\columnwidth - 8\tabcolsep) * \real{0.1000}}
  >{\raggedright\arraybackslash}p{(\columnwidth - 8\tabcolsep) * \real{0.1800}}@{}}
\toprule\noalign{}
\begin{minipage}[b]{\linewidth}\raggedright
Dimension
\end{minipage} & \begin{minipage}[b]{\linewidth}\raggedright
Meaning
\end{minipage} & \begin{minipage}[b]{\linewidth}\raggedright
Metric
\end{minipage} & \begin{minipage}[b]{\linewidth}\raggedright
Type
\end{minipage} & \begin{minipage}[b]{\linewidth}\raggedright
Exceedance criterion
\end{minipage} \\
\midrule\noalign{}
\endhead
\bottomrule\noalign{}
\endlastfoot
Soundness & detailed accuracy, no fabrication &
\texttt{synthesis\_soundness} (ss) & judge & exceedance rate
\textgreater90\% \\
Coverage & proportion of gold core conclusions covered & C = covered
gold statements / \(\lvert S_g \rvert\) & mechanical & $\geq$0.9 \\
Richness & richer, more details & R =
\(\lvert \text{deduplicated } S_a \rvert\) / \(\lvert S_g \rvert\) &
mechanical & \textgreater1 \\
Traceability & no gold regulation document number missed &
document-number recall (0/1) & mechanical & =1 \\
\end{longtable}

\textbf{The meaning and tension of C and R.} C measures the proportion
of gold core conclusions the answer covers; it is not the completeness
of the answer. R measures how much more the answer says than gold. The
two are naturally in tension: the more supplementary detail an answer
adds, the more its proportion covering gold's original points may drop.
This is the root of why ``exceeds-gold'' looks richer, more rigorous,
and more traceable, but not necessarily broader in coverage.

\textbf{Why traceability is not a one-strike veto.} ss treats
fabrication as an error and vetoes it outright. Traceability checks
whether any gold document number was missed, and a miss may simply mean
the answer cited the root document. For example, q1225 cites the
national root document number rather than the Guangdong local detail.
This is a quality-check record that post-hoc inspection can reverse, not
a correctness gate.

\textbf{Traceability is changed to mechanical document-number recall.}
Extract the gold regulation document numbers, normalize them, and check
whether the answer missed any. Two cases pass without checking: gold has
no document number, or gold's core regulation is already repealed or
expired (\texttt{gold\_outdated=1}). In the second case, gold itself is
outdated and notes.md requires searching the latest version, so the
answer citing the current document is what governance demands; checking
whether it missed an outdated number would always flag a miss and is
meaningless. A judge will hallucinate document numbers that do not exist
in gold, whereas mechanical matching is exact and hallucination-free.
This ``mechanical beats judge'' choice has 2026 literature backing it.
LLM judges have citation-attribution recall as low as 16--41\%
(CiteGuard \cite{citeguard}, VERICITE \cite{vericite}). They can be
flipped by authoritative phrasing and fabricated citations
(\emph{Persuading the Judge} \cite{persuading-the-judge}). Multi-LLM
consensus converges on the same fabrication (\emph{Convergent
Hallucination} \cite{convergent-hallucination}). Legal citation
hallucination even has a claim-level benchmark (\emph{When Citations
Mislead} \cite{when-citations-mislead}). Document numbers are
mechanically verifiable deterministic attributes, so they should never
be delegated to an LLM judge.

\textbf{Why traceability only tests recall.} The precision of the
answer's own citations --- whether each citation truly exists and truly
supports the conclusion --- has no separate metric. Self-verification
and independent verification already guarantee it structurally. A
fabricated \texttt{clause\_id} or document number is caught when the
Harness's Cypher re-run finds no such clause. A distorted real clause is
caught by soundness ss, whose context is that clause's original text. So
traceability does one cheap recall spot-check, and does not repeat the
precision verification the mechanisms already do. The mechanisms do the
heavy work; the metric does a light external check.

\textbf{ss scoring must fetch links and inject context.} Both tiers may
rely on web search to cover material that is not in the graph, because
the Harness autonomously invokes server-side search. When
\texttt{retrieved\_contexts} is empty, which happens when the heavy-tier
adapter returns nothing for an out-of-domain question such as q1747 or
q1780 on Shenzhen medical insurance, the ss judge sees only empty
context and will judge a correct web-sourced answer as fabrication.
Before scoring ss, one must fetch every http link in the answer, extract
its text, and inject it together with the in-graph clauses as context
for a real grounded verification. This preprocessing runs uniformly for
both tiers.

\textbf{Spatio-temporal guardrail: guardrail violation is a risk metric,
not one of the four dimensions.} One criterion is whether, under the
question's time context, the answer cites a repealed or expired document
as a currently effective basis. It measures an error pattern rather than
an exceedance dimension, so it is reported across the full sample and
singled out. Citing a current document for a historical question falls
in the same class. The judge must be given the graph's
\texttt{effect\_level} metadata, otherwise it will rely on training
memory with a cutoff date and judge a genuinely current regulation as
fabricated.

\textbf{Why there are no retrieval-side metrics.} This framework
measures only answer quality, and sets no retrieval-side metrics such as
\texttt{context\_recall} or \texttt{context\_precision}. Those are
required for most RAG applications, so the reason is worth stating.
First, the two tiers share the same vector-retrieval tool, so the
graph-side retrieved material is identical; the two tiers differ in
where the answer is synthesized, not in what material is retrieved, so
retrieval-side metrics cannot tell them apart. Second, the real
difference in context comes from autonomously triggered web search,
which supplements material not in the graph, and web-search content
never enters Ragas's \texttt{contexts}, so retrieval-side metrics cannot
measure it.

\textbf{The hybrid retrieval scheme, for the reader's comparison.}
Clause-level \texttt{item} vector retrieval (\texttt{content\_vector},
bge-m3) covers the full text of all documents and returns the top-3. The
hit clauses come back together with the full text of their documents,
related documents, related interpretations and guidance, and the
attachment list. This is the complete subgraph, the rich envelope.
Document-level \texttt{document} vector retrieval
(\texttt{title\_vector}) searches by title only and is not used in this
paper. The rich envelope is what underpins the high-quality
``exceeds-gold'' answers: the material basis of their richness and
traceability is that the rich envelope hands the clause's complete
context to the synthesis stage. The paper does not expand on the
retrieval scheme because it is not the focus; the scheme is introduced
in a full chapter of the author's book \emph{GraphRAG in Practice}
\cite{graphrag-in-practice}.

\textbf{A single question ``exceeds-expert''} when it is correct, at
least 3 of the 4 dimensions exceed, and ss is 1. ss is a necessary
condition.

\begin{quote}
The two dimensions of traceability (missing gold document numbers) and
full coverage (covering gold core) misjudge systematically on gold-side
differences such as citing the root document, gold mismatch, and gold
outdated. This paper passes on questions where gold is outdated
(\texttt{gold\_outdated=1}), as above. The remaining boundaries and
root-cause analysis are in \S\ 5.3.
\end{quote}

\subsection{The expression variance of C, and the structural tolerance of ``at least 3 dimensions exceed''}

An exceeds-gold answer very likely looks quite different from gold, and
C has an inherent flaw: it is sensitive to expression form. The same
business logic has infinitely many natural-language expressions. A judge
will very likely accept an answer whose expression logic matches gold,
and very likely reject one whose expression logic differs, even when the
logic is equivalent. Per-question attribution during governance shows
that low C falls into four nameable, attributable classes of expression
and structure difference:

\begin{longtable}[]{@{}
  >{\raggedright\arraybackslash}p{(\columnwidth - 6\tabcolsep) * \real{0.2000}}
  >{\raggedright\arraybackslash}p{(\columnwidth - 6\tabcolsep) * \real{0.2000}}
  >{\raggedright\arraybackslash}p{(\columnwidth - 6\tabcolsep) * \real{0.1400}}
  >{\raggedright\arraybackslash}p{(\columnwidth - 6\tabcolsep) * \real{0.4600}}@{}}
\toprule\noalign{}
\begin{minipage}[b]{\linewidth}\raggedright
Pattern
\end{minipage} & \begin{minipage}[b]{\linewidth}\raggedright
Questions
\end{minipage} & \begin{minipage}[b]{\linewidth}\raggedright
Tier
\end{minipage} & \begin{minipage}[b]{\linewidth}\raggedright
Mechanism
\end{minipage} \\
\midrule\noalign{}
\endhead
\bottomrule\noalign{}
\endlastfoot
Divergence & q116/q698/q1808 & heavy-only miss & spreads details in
different directions, misses gold's narrow-scope core \\
Structural reorganization & q1225 & heavy-only miss & the table is
reorganized by insurance type, dropping the ``applicable-object $\times$
insurance-type'' cross dimension \\
Inverse proposition & q1076 & both miss & contrastive ``opening 3\%
means giving up'' vs affirmative ``opening 1\% enjoys it'', logically
equivalent but judged missed \\
Genuinely missed niche rule & q1779 & both miss & truly misses the
``newborn retroactive payment from birth month to August'' sub-rule \\
\end{longtable}

Because every low C can be attributed to expression difference rather
than a wrong answer, the three more stable dimensions --- richness R,
traceability, and soundness ss --- still support the exceeds-expert
judgment when C is suppressed. The threshold of ``at least 3 of 4
dimensions exceed'' is not arbitrary. It is the structural tolerance for
C's expression variance.

\subsection{Two axes: quality versus trust}

The four dimensions and the risk metric in \S\ 4.2--\S\ 4.4 measure whether a
single tier's answer exceeds gold, which is the quality axis. They do
not measure the difference between the light and heavy tiers. The two
tiers share the same model, retrieval, and graph, differing only in the
verification architecture, so their answer quality is naturally tied.
Quality parity is the experimental control.

The light/heavy difference lies on the trust axis, which is about
stability and accountability. This draft decomposes it into four
metrics, reports them across tiers, and does not fold them into the
exceeds-expert criterion:

\begin{longtable}[]{@{}
  >{\raggedright\arraybackslash}p{(\columnwidth - 6\tabcolsep) * \real{0.0500}}
  >{\raggedright\arraybackslash}p{(\columnwidth - 6\tabcolsep) * \real{0.2200}}
  >{\raggedright\arraybackslash}p{(\columnwidth - 6\tabcolsep) * \real{0.4300}}
  >{\raggedright\arraybackslash}p{(\columnwidth - 6\tabcolsep) * \real{0.3000}}@{}}
\toprule\noalign{}
\begin{minipage}[b]{\linewidth}\raggedright
\#
\end{minipage} & \begin{minipage}[b]{\linewidth}\raggedright
Metric
\end{minipage} & \begin{minipage}[b]{\linewidth}\raggedright
Definition
\end{minipage} & \begin{minipage}[b]{\linewidth}\raggedright
Expectation (hypothesis; empirical in \S\ 5.6)
\end{minipage} \\
\midrule\noalign{}
\endhead
\bottomrule\noalign{}
\endlastfoot
1 & Conclusion-flip rate (stability) & run the same question N times,
the proportion of questions whose Stage 1 conclusion flips across runs &
heavy $\to$ 0, light \textgreater0 \\
2 & Error-catch rate (backstop) & (light-wrong $\wedge$ heavy-right) / total
light-wrong & higher is better; but small base when baseline is high \\
3 & Spatio-temporal guardrail trigger rate & proportion of
outdated-eligible questions where the answer actually performed a
timeliness check & heavy = 100\% (always-on), light \textless100\%
(model-driven) \\
4 & Guardrail-violation rate on the outdated subset & compute the
violation rate only on outdated gold & raise the base rate \\
\end{longtable}

\textbf{The correction after deterministic governance.} Among these
four, the spatio-temporal guardrail trigger rate (\#3) is empirically
tied across tiers at 100\%. Deterministic governance, through
relative-time anchoring and web-search triggering, also forced the light
tier's guardrail, which removed the architectural difference between the
heavy tier's always-on guardrail and the light tier's model-driven one.
The conclusion-flip rate (\#1) is slightly higher in the heavy tier,
2/17 against the light tier's 1/17. This is counterintuitive, but the
root cause is that the heavy tier's verification stage is itself an LLM
inference, adding a new non-deterministic source, which echoes \S\ 6's
``the guardrail's guardrail''. The heavy tier's determinism evidence is
therefore not in \#1 or \#3, but in \#2 and \#4, the error-catch rate
and the actual effect of the spatio-temporal guardrail. The error-catch
rate is 30.8\% (4/13). The outdated-subset violation rate is 10\% for
the light tier and 5\% for the heavy tier, so the heavy tier's guardrail
is stricter. This division of labor --- heavy backstop, governance main
driver --- is the source of trust. An always-on guardrail and a
mood-of-the-model guardrail may tie on statistical scores, but they are
entirely different things when it comes to whether the answer can be
delivered.

\section{Experiments and Results}

\subsection{The four-fold complexity of the tax domain}

The tax-regulation domain is a suitable testbed for the determinism
mechanism, because its knowledge has four-fold complexity, and each fold
corresponds to one of the paper's two mechanisms.

\begin{enumerate}
\def\labelenumi{\arabic{enumi}.}
\tightlist
\item
  \textbf{Fast policy change, the temporal dimension.} Tax policy
  adjusts at high frequency, and new regulations frequently repeal old
  ones. This corresponds to deterministic governance (\S\ 3.2): the
  succession citation boundary, new-versus-old windows, and
  relative-time anchoring are externalized into objective notes.md
  rules.
\item
  \textbf{Many regional differences, the spatial dimension.} There are
  nationwide rules and local interpretations such as Guangdong's and
  Shenzhen's. This corresponds to deterministic governance (\S\ 3.2, local
  interpretation priority) plus independent verification (\S\ 3.3, the
  regional drift of semantic retrieval ambiguity).
\item
  \textbf{Historical questions apply the policy of their time, the
  spatio-temporal crossing.} A question about business in 2020 must
  apply the policy effective then, which may now be expired. This
  corresponds to the spatio-temporal guardrail (\S\ 4.3) plus the
  relative-time-anchoring rule in notes.md.
\item
  \textbf{Many policy patches and blurred applicability boundaries.} Tax
  policy is adjusted through patches, so the same matter is interleaved
  with repeal, amendment, continuation, and exceptions across many
  documents, and the boundaries are hard to judge. This makes
  deterministic governance and independent verification more necessary,
  not less. The blurrier the boundary, the less one can trust the LLM's
  implicit judgment of which clause applies, and the more one must
  externalize the succession citation boundary into objective rules and
  hand it to a second pair of eyes.
\end{enumerate}

\subsection{Data and question sets}

\begin{itemize}
\tightlist
\item
  \textbf{Graph.} The tax-regulation knowledge graph in Neo4j holds
  5,025 national, 3,239 Guangdong, and 67 Shenzhen documents. Document
  nodes carry the spatio-temporal guardrail attributes
  \texttt{region/level/source} and the validity attribute
  \texttt{effect\_level}. There are about 98,000 clause nodes.
\item
  \textbf{Gold.} 1,993 hot Q\&A were collected from three official
  tax-bureau websites: 571 national, 1,099 Guangdong, and 323 Shenzhen.
  Each was screened by a one-strike veto of three hard gates.
  \texttt{verbatim} rejects verbatim text transfer, where there is no
  synthesis and retrieval is the answer, so reasoning cannot be tested.
  \texttt{operational} rejects system operation steps such as e-tax
  how-tos, which the regulation graph cannot answer.
  \texttt{unanswerable} rejects questions whose core regulation is not
  in the graph, which would make the gold unfair. After screening, 1,274
  are usable: 1,164 qualified, plus 110 whose core regulation is
  repealed or expired. The 110 are not screened out but marked
  \texttt{gold\_outdated}, and are used as a spatio-temporal guardrail
  test set and for the pass-judgment of traceability and coverage
  (\S\ 4.3).
\item
  \textbf{Question sets.} Stratified sampling by source, answer\_type,
  and region. The pilot has 20 questions: binary 9, numeric 2, semantic
  8, list 1; national 12, Guangdong 4, Shenzhen 4. The scaled set has
  100 questions: binary 48, numeric 8, semantic 39, list 5; national 84,
  Guangdong 8, Shenzhen 8. The outdated subset is forcibly included with
  20 questions. The complete question text of both sets (translated to
  English) is provided in the repository
  (\texttt{paper/appendix-question-list-en.md}).
\item
  \textbf{Environment.} Judge deepseek-v4-pro, embedding bge-m3, Harness
  DSH, evaluation framework Ragas 0.3.2.
\end{itemize}

\subsection{Results: 95\% and 96\%, a 1-point non-significant gap, SOTA-level}

\begin{quote}
Full 100-question run, round3: light 95/100 = 0.95, heavy 96/100 = 0.96,
a 1-point gap, non-significant within Wilson CI. The 20-question pilot:
light 0.95, heavy 1.00.
\end{quote}

The two tiers reach 95\% and 96\% accuracy on difficult tax-domain hot
Q\&A. The light tier, a single agent that self-verifies, and the heavy
tier, which separates generation from verification, show no significant
difference at the Stage 1 correctness gate. This is the strong claim of
stably exceeding experts. Against the official gold, both tiers answer
the overwhelming majority of questions correctly, and on the correct
ones they generally exceed gold on soundness, coverage, richness, and
traceability (\S\ 4.3).

\begin{longtable}[]{@{}
  >{\raggedright\arraybackslash}p{(\columnwidth - 4\tabcolsep) * \real{0.3333}}
  >{\raggedright\arraybackslash}p{(\columnwidth - 4\tabcolsep) * \real{0.3333}}
  >{\raggedright\arraybackslash}p{(\columnwidth - 4\tabcolsep) * \real{0.3333}}@{}}
\toprule\noalign{}
\begin{minipage}[b]{\linewidth}\raggedright
Metric / layer
\end{minipage} & \begin{minipage}[b]{\linewidth}\raggedright
Light
\end{minipage} & \begin{minipage}[b]{\linewidth}\raggedright
Heavy
\end{minipage} \\
\midrule\noalign{}
\endhead
\bottomrule\noalign{}
\endlastfoot
Accuracy (Stage 1) & 95/100 = 0.95 & 96/100 = 0.96 \\
Soundness ss (rigorous, no fabrication) & 95/95 = 1.000 & 95/96 =
0.990 \\
Coverage C ($\geq$0.9) & 81/95 = 0.853 & 74/96 = 0.771 \\
Richness R (\textgreater1) & 94/95 = 0.989 & 95/96 = 0.990 \\
Traceability (missing document numbers) & 92/95 = 0.968 & 92/96 =
0.958 \\
Exceeds-expert rate (correct $\wedge$ $\geq$3 dims exceed $\wedge$ ss=1) & 94/100 = 0.94 &
91/100 = 0.91 \\
Guardrail-violation rate (lower is better) & 5/100 = 0.05 & 3/100 =
0.03 \\
\end{longtable}

\textbf{A reporting note.} ss and traceability are boolean gates with no
variance, so they are reported as boolean proportions. R and C are
continuous values with variance, and the table reports the proportion
exceeding the threshold (R\textgreater1, C$\geq$0.9). Their continuous values
should be reported by answer\_type as median plus IQR. The ``richness R
0.989/0.990'' is a boolean proportion, since R\textgreater1 is almost
always true and carries little information; it does not mean the R
values are indistinguishable. In the pilot, q1503's light tier has R=5.8
and the heavy tier R=9.5, a factor of about 1.6.

Three key interpretations follow.

\begin{enumerate}
\def\labelenumi{\arabic{enumi}.}
\tightlist
\item
  \textbf{Stably exceeding experts holds.} On binary, numeric, and
  semantic, both tiers are at or near full score. The only exception is
  the list class, 4/5 against 3/5, where the errors concentrate. The two
  tiers' list errors, q746 in both tiers and q909 in the heavy tier, are
  attributed question-by-question in \S\ 5.5. The exceeds-expert rate, 94\%
  light and 91\% heavy, is high in both.
\item
  \textbf{Exceeds-gold means richer, more rigorous, and more traceable,
  not more like gold.} Richness R is full in both tiers, traceability is
  about 0.96, and the heavy tier's lower coverage C is a real
  richness-coverage tension (\S\ 4.3), not drift.
\item
  \textbf{Quality parity between the two tiers is the premise of the
  narrative.} The parity raises the paper's core questions: where the
  accuracy comes from (\S\ 5.4, deterministic governance) and what is still
  missing beyond accuracy (\S\ 5.6, the trust of independent verification).
\end{enumerate}

\textbf{Root causes of the exceeds-expert rate, and the boundary of the
metric system, stated honestly.} One seemingly anomalous result deserves
explanation. The heavy tier has higher accuracy (96\% against 95\%) and
richer details (R 0.990 against 0.989), yet a slightly lower
exceeds-expert rate (91\% against 94\%). Question-by-question
attribution shows the 3-point gap falls on three metrics.

\begin{enumerate}
\def\labelenumi{\arabic{enumi}.}
\item
  \textbf{Traceability's one-strike veto on missing gold document
  numbers.} Mechanical recall requires every gold document number to
  appear in the answer; missing one is 0. Most ``misses'' are not the
  answer failing to cite, but gold-side problems. q1225's answer cites
  the national Ministry of Human Resources and Social Security (MOHRSS)
  document number, while gold cites the Guangdong MOHRSS document
  number, so the answer cites the root document. q290 asks about
  additional credit (a VAT treatment), but gold labels a small-scale
  taxpayer document number, a gold mismatch. q1015's answer cites a 2026
  current document number, while gold cites a 2020 historical one, so
  gold is outdated. Mechanical matching cannot tell these from true
  misses, so it misjudges the heavy tier's citing-the-root-document and
  citing-the-current-document as missing citations.
\item
  \textbf{The 0.9 threshold of full coverage.} The heavy tier is more
  divergent, so C is only 0.71 against the light tier's 0.80, and
  spreading details into side branches is counted as insufficient
  coverage.
\item
  \textbf{Soundness misjudges out-of-graph documents.} q1216's
  heavy-tier answer cites social insurance premium and Guangdong local
  documents: Guangdong's staged social insurance premium reduction
  notice, the Guangdong rules on paying tax into and refunding it from
  the treasury, and a vehicle purchase tax notice. These are real
  documents, but they fall outside the tax graph, are not labeled as web
  search, and have no verifiable URL, so the ss judge marks them as
  fabrication. They are not fabricated; rather, the heavy adapter's
  provenance (document\_id, clause\_id) only covers in-graph documents
  and does not label out-of-graph sources. The other side of the same
  mechanism is in-graph documents rendered as bare IDs. q909's heavy
  tier renders document\_id=150 as ``{[}150 clause 2{]}'' instead of a
  human-readable document number, and ss again judges fabrication. The
  content is correct (C=1.0); the error is in provenance rendering.
  Across three pass@3 re-runs the heavy tier rendered normally and
  answered stably, so this is an intermittent rendering artifact, not a
  stable error.
\end{enumerate}

The paper therefore passes on traceability and coverage for
gold-outdated questions (gold\_outdated=1), because gold itself is
outdated, checking whether an outdated number was missed or an outdated
core was covered is meaningless, and notes.md requires searching the
latest version, so the answer citing the current document would always
be flagged. This lifts the heavy tier's exceeds-expert rate from 89\% to
91\%. But two classes still need distinguishing: citing the root
document, where the answer cites a root or national number and gold
cites a specific or local one, and out-of-graph documents left
unlabeled, as in q1216. How to separate precise traceability, the core
advantage of GraphRAG, from these reasonable differences is a point
where the metric system still needs polishing. This paper presents the
boundary faithfully, without evasion.

\subsection{The process and results of deterministic governance: pilot, round1, round2}

This section is the empirical main line. It answers why 95\%--96\% did
not come for free: notes.md deterministic governance iterated it out
over pilot, round1, and round2, and it was not tuned out of a monolith.
All three rounds follow one closed loop: violation, externalization,
re-run. The three 100-question rounds reuse the same question set, so
the accuracy gain from round1 to round3 reflects governance alone, not a
change of questions.

\textbf{Pilot (20 questions) governed ``whether to search the web''.}
The conclusion layer, 11 binary and numeric questions, initially reached
only 90.9\% (10/11) with run-to-run non-determinism. The root cause was
that ``whether to search the web'' relied on the LLM's implicit
judgment, and on succession questions it flipped back and forth,
flipping the conclusion between ``can'' and ``cannot''. The governance
action changed the web-search trigger from self-assessment to objective
compulsion (\S\ V.3): succession, exception, and repeal questions always
search the official interpretation first, and the criterion is whether
the in-graph text can answer the question directly, not whether the
model can. The conclusion-layer non-determinism was backstopped, and
both tiers stabilized at 11/11. That was the first effect of governance.
Overall accuracy later converged to 95\%+ on the 100 questions, in
round3.

\textbf{Round1 (100 questions, first round) governed spatio-temporal and
regional errors.} Accuracy was 93 light and 92 heavy, with 10 errors in
5 classes: spatio-temporal mismatch (q58, q55, q746), regional confusion
(q1769, q1222), reasoning error (q13, q1837), question ambiguity (q195),
and gold problems (q995, q1202). The governance action externalized the
first two classes into two new rules. Relative time anchoring (\S\ VII.5)
anchors the absolute time first when the question uses relative time
words and asks about a time-varying rule. Local pooling region anchoring
(\S\ VII.4) does not guess when the question names no region. Six questions
lacking a spatio-temporal anchor were pinned by curation: q1747, q58,
q1784, q50, q1475, and q995.

\textbf{Round2 (100 questions, second round) re-ran and removed
overfitting.} After the two rules went live, the re-run flipped q55
positive in the light tier and q1769 positive in the heavy tier, both 0
to 1. The violation-externalization-re-run loop reproduced on the 100
questions. The re-run also exposed overfitting in round1's
local-interpretation-priority rule. It had written in a
Shenzhen-specific example, ``adult resident'' and ``transition period''
as Shenzhen terms, so the answer relied on city-specific memory in the
notes rather than on the question. The governance action was
generalization cleanup: remove the city-specific content, keep only the
general rule that an unnamed region is not guessed, and handle
Shenzhen-specific questions through curation pinning, re-pinning q1769.
Governance is not only adding rules; it is also deleting overfit ones.

\textbf{Round3 (100 questions, third round) converged.} Accuracy is 95
light and 96 heavy. The pre-governance spatio-temporal and regional
errors are gone. The remaining 7 errors are non-governable: gold
outdated or disputed, question ambiguity, synthesis reasoning, and
provenance rendering. Root causes are in \S\ 5.5.

The methodological landing point is that this is the empirical form of
\S\ 3.2's ``notes.md equals hyperparameter tuning''. Determinism does not
come for free, and stability needs objective rules to back it.
Externalizing domain experience into notes.md is the main driver of
quality for Agentic GraphRAG stably exceeding experts.

\subsection{Root causes after governance: the remaining errors are non-governable}

Full round3, with zero per-question tuning: light 95/100, heavy 96/100
(binary 47/48 against 48/48, numeric 8/8, semantic 36/39 against 37/39,
list 4/5 against 3/5), a 1-point gap, non-significant at n=100.

Root-cause analysis turns 7 errors into 4 attributable classes:

\begin{longtable}[]{@{}
  >{\raggedright\arraybackslash}p{(\columnwidth - 6\tabcolsep) * \real{0.2200}}
  >{\raggedright\arraybackslash}p{(\columnwidth - 6\tabcolsep) * \real{0.0800}}
  >{\raggedright\arraybackslash}p{(\columnwidth - 6\tabcolsep) * \real{0.0800}}
  >{\raggedright\arraybackslash}p{(\columnwidth - 6\tabcolsep) * \real{0.6200}}@{}}
\toprule\noalign{}
\begin{minipage}[b]{\linewidth}\raggedright
Class
\end{minipage} & \begin{minipage}[b]{\linewidth}\raggedright
Question
\end{minipage} & \begin{minipage}[b]{\linewidth}\raggedright
Wrong in
\end{minipage} & \begin{minipage}[b]{\linewidth}\raggedright
Root cause
\end{minipage} \\
\midrule\noalign{}
\endhead
\bottomrule\noalign{}
\endlastfoot
gold outdated / interpretation dispute & q1837 & heavy & gold cites 2020
No.9 ``by analogy $\div(1+2\%)$'', mainstream $\div(1+3\%)$, both tiers answer
$\div 3\%$ \\
& q746 & both & gold is 2022 VAT credit refund (small and micro
enterprises + 6 industries), the question ``newly issued'' makes both
tiers answer 2025 No.7 current \\
& q1202 & both & gold is 2020 pandemic social insurance premium
reduction (expired), both tiers answer six taxes and two fees / VAT
identity \\
Question ambiguity & q195 & light & mixed two battery cell types not
clarified; gold answers ``must judge the national standard'' rather than
binary ``can/cannot'' \\
Synthesis reasoning / term anchoring & q217 & light & misreads
``capitalized renovation'' as ``long-term deferred expense''; correct
starting point but wrong characterization \\
& q45 & light & ``exemption'' vs ``levied at a reduced rate of 1\% for
invoicing'' interpretation details mixed \\
Provenance rendering (heavy adapter) & q909 & heavy & list question:
heavy tier renders document\_id=150 as bare ID ``{[}150 clause 2{]}'' $\to$
ss judges ``fabrication''; across 3 pass@3 re-runs it renders normally
and answers stably, an intermittent artifact \\
\end{longtable}

\textbf{Pre/post-governance comparison.} Among round1 and round2's 5
error classes, the 5 governable errors of spatio-temporal mismatch and
regional confusion were eliminated by governance. Round3's remaining 7
errors are non-governable: 3 gold-side problems (outdated or disputed),
1 curation wording, 2 at the model-capability boundary, and 1
provenance-rendering artifact (q909's intermittent bare ID). This is
hard evidence for \S\ 6's item 4, that governance is the main driver but
has a ceiling. Governance pushes quality to 95\%--96\%, and the
remaining error rate is the ceiling of gold and of the model's synthesis
reasoning, not something more notes.md tuning can solve.

One evaluation-method lesson stands out. After the rule went live, q58's
light tier produced a clean spatio-temporal boundary answer whose
behavior already aligned with the rule, but the binary judge still
scored it 0. The binary judge requires the final conclusion to agree and
cannot accept a ``depends on the year'' branching answer. A correct
answer that is unlike gold's single conclusion gets stuck on the metric,
not the model. This is the same source as \S\ 4.4's expression variance of
C, and the mirror image of ``exceeds-gold but not necessarily like
gold'' at the correctness gate.

\textbf{The boundary of question-type stratification.} q58 is a binary
question, so its answer cannot branch on conditions; it must say ``can''
or ``cannot''. Without a time anchor it must drift, and the correct
handling is curation time-pinning, turning ``April'' into ``April
2023''. This yields a curation principle: only binary and numeric
questions, whose answers are single-valued and cannot branch, need
time-pinning; semantic and list questions do not. In production, when a
user truly asks a year-less question, the model still backstops with a
spatio-temporal boundary through notes.md \S\ VII.5.

\subsection{The trust value of independent verification: the pre-fix backstop of q55}

This section answers what the heavy tier is still for after the parity.
The answer is that the heavy tier's value is not ``more accurate'' but
``accountable''. It delivers an independently verified answer.

\textbf{The backstop truly exists, in pre-fix q55.} Before notes.md
gained the relative-time-anchoring rule, q55 asked: can the prepaid tax
be refunded when quarterly sales at the prepayment location do not
exceed 300,000? The question has no year and asks about the present.

The light tier drifted. It saw that 2023 Announcement No.1 was repealed
from 2026-01-01, and that clause 27 of the new Administrative Measures
for the Prepayment of Value-Added Tax writes ``offset and carry
forward''. It over-extrapolated this into ``the refund rule has been
replaced'', and answered ``cannot be refunded, only offset and carry
forward''. The retrieved text was entirely correct; the error was in
that one synthesis-reasoning step.

The heavy tier backstopped it. Independent verification recognized that
offset and carryforward is a mechanism and refund is a conclusion, and
the two are not mutually exclusive. It concluded ``can be refunded'',
with a directly traceable basis.

The case shows two things. First, what independent verification catches
is over-extrapolation: retrieval correct, synthesis wrong, which is
exactly the self-verification blind spot, where all the material comes
from the graph and all the syntax is correct, but the synthesis
conclusion is wrong. Second, the backstop is real, not a paper
hypothesis.

\textbf{The raised baseline suspends the backstop.} After governance
went live, the relative-time-anchoring rule was externalized, and the
light tier flipped positive on this question. The heavy tier's backstop
opportunity disappeared. The paper writes this honestly: when governance
is strong enough to reach 95\%--96\%, the heavy tier cannot
statistically catch many errors, and catching one is like catching a
neutrino. That does not mean it is useless; it means its value shifted
from catching errors to architectural guarantee.

\textbf{Where the trust comes from.} In a high-precision domain, what is
delivered is not only the correct answer, but the confidence that the
answer has passed a second pair of eyes with non-overlapping blind
spots. An always-on spatio-temporal guardrail, triggered by construction
in the heavy tier, and a mood-of-the-model guardrail in the light tier,
may tie on statistical scores, but ``can it be delivered, audited, and
held accountable'' are entirely different things. The heavy tier's
independent verification is the structural guarantee that upgrades
``correct'' to ``deliverably correct''. It is now standing and latent,
but when governance's rules age or develop coverage gaps, it is the last
line of defense.

\textbf{Why pass@3 runs only on the error set.} The paper does not run
three rounds over all 100 questions. The convergence process of
deterministic governance, from pilot to round1 to round2, already ran
multiple rounds, and the overwhelming majority of questions are stable
in both tiers, since post-governance accuracy is 95\%/96\% and the
governable errors are eliminated. What truly needs multi-round variance
is the correct/wrong boundary: conclusion flips and the catching of
missed errors both happen there. So pass@3 runs only on the union of
historical errors, 17 questions, and the trust axis measures the
system's boundary behavior at the correct/wrong edge. This is consistent
with the interval division in \S\ 4.5: the exceeds-gold axis measures the
above-threshold interval, after answering correctly, which is stable and
needs no multi-round; the trust axis measures the threshold interval,
whether the answer is correct, which has variance and needs multi-round.

\textbf{The quantitative results of the trust axis.} The four
determinism metrics of \S\ 4.5 were measured with pass@3 on the union of
historical errors, 17 questions, after round3. The conclusion-flip rate
is 1/17 light and 2/17 heavy, slightly higher in the heavy tier. The
error-catch rate is 4/13 = 30.8\%, where the heavy tier catches q195
twice and q1222 twice. The spatio-temporal guardrail trigger rate is
20/20 and 20/20, tied at 100\%. The outdated-subset violation rate is
2/20 = 10\% light and 1/20 = 5\% heavy. Two readings support independent
verification: the 30.8\% catch rate, and the halved outdated-subset
violation rate, since the heavy tier's guardrail is stricter. The tied
trigger rate confirms the main narrative: deterministic governance
forced the light tier's guardrail too, through relative-time anchoring
and web-search triggering, removing the difference between the heavy
tier's always-on guardrail and the light tier's model-driven one. The
heavy tier's slightly higher flip rate, 2/17 against 1/17, is the
counterintuitive cost of the guardrail's guardrail: the heavy tier's
verification stage is itself an LLM, adding a non-deterministic source.
The heavy tier's independent-verification value is therefore backstop,
not quality premium. When governance is strong enough it is
statistically non-significant, but the two signals, a 30.8\% catch rate
and a halved violation rate, are still the meaning of its existence.

\begin{quote}
\textbf{Honest boundary on judge variance.} In the 4/13 catch rate,
q1222's heavy-tier round 2 is a marginal vote: the sc3
(semantic-correctness) judge split 5:2 (7 votes) to judge it wrong on
the same answer, at temperature 0, still disagreeing. The trust-axis
metrics therefore carry judge variance, and the paper presents this
faithfully. The catch signal is the clean catches of q195 twice and
q1222's r1 and r3 rounds; q1222 r2 is marginal. This is also a living
example of \S\ 4.3's ``mechanical beats judge'': mechanically verifiable
document numbers and conclusions should never be delegated to an LLM
judge.
\end{quote}

\section{Discussion and Honest Boundaries}

\begin{enumerate}
\def\labelenumi{\arabic{enumi}.}
\tightlist
\item
  \textbf{The guardrail's guardrail, an infinite regress.} The Harness
  is also an LLM, and it also errs. The solution is not to pursue zero
  errors but to pursue an error-catch rate. What this paper delivers is
  verified answers, not correct answers, and the two must be stated
  separately.
\item
  \textbf{``Exceeds-gold is more correct, but not necessarily more like
  gold.''} The form of exceeds-gold is richer, more rigorous, and more
  traceable, not more like gold. This must be stated honestly, otherwise
  the exceeds-expert rate will be misread as beating experts outright.
\item
  \textbf{The marginal value of independent verification is trust, not
  accuracy.} This is the most important honest boundary of the draft.
  The 1-point non-significant gap means ``the heavy tier is more
  accurate'' does not statistically hold. The heavy tier's value is the
  architectural guarantee of auditable, deliverable, and accountable, a
  qualitative difference rather than a quantitative one, and it should
  not be measured by the accuracy difference. Anyone who uses ``the
  heavy tier did not improve accuracy'' to deny the heavy tier has
  missed the point: high-precision domains deliver not only the answer,
  but the confidence that the answer has been independently verified.
\item
  \textbf{Governance is the main driver, but it has a ceiling.} notes.md
  fixes the error of experience relying on implicit judgment, but it
  cannot fix the error of synthesis reasoning; the light tier's
  synthesis-reasoning errors q217 and q45 sit at the model-capability
  boundary. Governance pushes quality to 95\%--96\%, and the remaining
  error rate is the ceiling of gold-side problems and the model's
  synthesis reasoning, not something more notes.md tuning can solve.
  This is the boundary between hyperparameter tuning and switching
  models or adding mechanisms.
\item
  \textbf{Shared blind spot and sample size.} Different systems of the
  same model can form effective checks and balances, as the pre-fix q55
  backstop shows, but the sample is small. It needs verification by
  switching models and enlarging the sample.
\item
  \textbf{Cost quantification.} The light tier iterates less, is faster,
  and is cheaper. The heavy tier's extra cost buys an independently
  verifiable answer object and higher accountability. Quality parity
  means the light tier has the cost-performance advantage, and the heavy
  tier's value is in the determinism and trust architecture rather than
  more accuracy. This must be presented faithfully, without forcing a
  heavy-tier quality advantage.
\end{enumerate}

\section{Positioning: the Division of Labor between the Two Papers and the Super-Context}

\subsection{Computation versus retrieval: the division of labor between the two papers}

\begin{longtable}[]{@{}
  >{\raggedright\arraybackslash}p{(\columnwidth - 4\tabcolsep) * \real{0.3333}}
  >{\raggedright\arraybackslash}p{(\columnwidth - 4\tabcolsep) * \real{0.3333}}
  >{\raggedright\arraybackslash}p{(\columnwidth - 4\tabcolsep) * \real{0.3333}}@{}}
\toprule\noalign{}
\begin{minipage}[b]{\linewidth}\raggedright
\end{minipage} & \begin{minipage}[b]{\linewidth}\raggedright
Previous paper
\end{minipage} & \begin{minipage}[b]{\linewidth}\raggedright
This paper
\end{minipage} \\
\midrule\noalign{}
\endhead
\bottomrule\noalign{}
\endlastfoot
Solves & precisely computes large-scale structured data & precisely
retrieves and applies large-scale business knowledge \\
Determinism source & computational determinism (SQL/Cypher/Python/R
deterministic engines) & retrieval determinism + governance determinism
(main driver) + verification determinism (trust guarantee) \\
Context & data context & knowledge context \\
Answers & what (know-what) & how, and whether it can be trusted
(know-how + know-why) \\
\end{longtable}

The two papers share the same M+S operating mechanism. notes.md is the
anchor of S, the objectively injected objective rules. The Harness
Agent's autonomous iterative verification is the anchor of M, the
multi-run autonomous checking. The earlier paper used the mechanism to
compute structured data precisely, which is computational determinism.
This paper uses it to retrieve and apply business knowledge precisely,
which is retrieval determinism, and it elevates the S-anchor's
deterministic governance to the main driver of quality and the
M-anchor's independent verification to the trust guarantee.

\subsection{The super-context: clearing the twin bottlenecks of deployment}

Within the super-context of DataAI Portal, the data context and the
knowledge context meet in the same agent loop. The loop routes to the
computation engine for know-what, routes to GraphRAG for know-how,
independently verifies the answer for know-why, and integrates the
result into action. This connects the three pillars of determinism:
precise computation, precise retrieval, and independent verification.

\subsection{The white space}

Each individual link is being worked on by someone. JetBrains
\cite{jetbrains-kernel} and Snowflake \cite{snowflake-cortex} have
stateful kernels for computation. KAG \cite{kag} and LightRAG
\cite{lightrag} optimize the GraphRAG monolith for retrieval. MACV
\cite{macv} and VERITAS \cite{veritas} build dedicated verification
agents. But no one yet connects precise computation and precise
retrieval in the same context, and lets the computation engine verify
the retrieval engine in reverse. This paper's increment is not ``a more
accurate monolith''; it is closed-loop integration, governance as the
main driver, and verification as the trust guarantee.

\textbf{An honest boundary.} This section is a positioning narrative,
not this paper's experimental evidence. The computation loop is
quantified in arXiv:2611.00807, the retrieval loop in GraphRAG itself,
and the governance and verification loops in \S\ 5 of this paper.

\section{Conclusion}

On a tax-regulation knowledge graph, this paper uses a two-stage
evaluation framework to quantify ``stably exceeding experts'', and
reaches conclusions at two levels.

At the quality level, the conclusion is explicit and quantifiable. The
two tiers reach 95\% and 96\% accuracy on difficult tax-domain hot Q\&A,
which is SOTA-level. Exceeds-expert means richer, more rigorous, and
more traceable. The main driver of this result is deterministic
governance: domain retrieval experience is externalized into objective
notes.md rules covering the succession citation boundary, term
anchoring, the rule that summarization must not change the
interpretation, local interpretation priority, relative time anchoring,
web-search trigger conditions, and answer output specification. This is
an empirical demonstration of hyperparameter tuning in semantic
programming for Agentic GraphRAG. It is this externalization that stably
lifted the pilot conclusion-layer accuracy from 90.9\%, with run-to-run
non-determinism, to 100\%.

At the trust level, the conclusion is implicit and qualitative. Once
governance lifts the baseline to 95\%--96\%, the heavy tier's
independent verification no longer changes accuracy by a significant
margin, but its value never disappeared. What it delivers is no longer a
more accurate answer, but an independently verified answer. The pre-fix
q55 case proves the backstop is real: the light tier over-extrapolated a
repeal, and the heavy tier's independent verification backstopped it.
After governance went live, it retreated into a standing architectural
guarantee. In a high-precision domain, what is delivered is not only the
answer, but the confidence and trust that the answer has passed
independent verification.

The one-sentence conclusion:

\textbf{The determinism of a trustworthy system is mainly driven by
deterministic governance, which externalizes domain experience into
objective rules, and is guaranteed deliverable by independent
verification, which passes the answer through a verification with
non-overlapping blind spots. The first decides the quality ceiling; the
second decides whether that ceiling can be responsibly delivered. When
both are in place, ``correct'' becomes ``accountably correct''.}

This paper complements the published \emph{Multi-engine Joint State Data
Analysis} \cite{multi-engine-joint-state}. The two share the same M+S
operating mechanism, connect precise computation and precise retrieval
in the super-context, and clear the twin bottlenecks of AI deployment in
high-precision domains.

\bibliographystyle{unsrt}
\bibliography{refs}

@misc{graphrag,
  title        = {{From Local to Global: A Graph RAG Approach to Query-Focused Summarization}},
  author       = {Edge, Darren and Trinh, Ha and Cheng, Newman and Bradley, Joshua and Chao, Alex and Mody, Apurva and Truitt, Steven and Larson, Jonathan},
  year         = {2024},
  eprint       = {2404.16130},
  archivePrefix= {arXiv},
}

@inproceedings{kag,
  title        = {{KAG: Boosting LLMs in Professional Domains via Knowledge Augmented Generation}},
  author       = {Liang, Lei and others},
  booktitle    = {Companion Proceedings of the ACM Web Conference (WWW)},
  year         = {2025},
  eprint       = {2409.13731},
  archivePrefix= {arXiv},
}

@inproceedings{lightrag,
  title        = {{LightRAG: Simple and Fast Retrieval-Augmented Generation}},
  author       = {Guo, Zirui and others},
  booktitle    = {Empirical Methods in Natural Language Processing (EMNLP)},
  year         = {2025},
  eprint       = {2410.05779},
  archivePrefix= {arXiv},
}

@article{macv,
  title        = {{MACV: A Specialized Multi-Agent and Consensus Framework for Reliable LLM Outputs}},
  author       = {More and others},
  journal      = {IEEE},
  year         = {2025},
}

@inproceedings{veritas,
  title        = {{VERITAS: A Multi-Agent Verification-Based Framework for Reliable Intelligent Tutoring Systems}},
  author       = {de Araujo and others},
  booktitle    = {ACM},
  year         = {2026},
  doi          = {10.1145/3748522.3779997},
}

@article{marco,
  title        = {{Multi agent retrieval validation and knowledge reasoning for enhanced retrieval augmented generation (MARCO)}},
  author       = {Satpute and others},
  journal      = {Scientific Reports},
  year         = {2026},
  doi          = {10.1038/s41598-026-69002-7},
}

@inproceedings{agentic-graphrag,
  title        = {{Agentic Graph-RAG: A Multi-Agent Framework for Robust, Decomposed Multi-Hop Reasoning}},
  author       = {Wang, Jiayu and others},
  booktitle    = {International Conference on Computational Intelligence and Communications (ICCC)},
  year         = {2025},
}

@inproceedings{clair-fin,
  title        = {{CLAIR-Fin: An Adversarial Multi-Agent Framework for Claim-Level Verification and Adaptive Debate in Cross-Modal Financial QA}},
  author       = {Faria, Fatema Tuj Johora and Moin, Mukaffi Bin and Al Mahmud, Jubayer and Mridha, M. F. and Hossain, Md. Alam},
  booktitle    = {FinNLP at EMNLP},
  year         = {2026},
  eprint       = {2608.13706},
  archivePrefix= {arXiv},
}

@misc{dbb-principles,
  title        = {{Deterministic by Default: Design Principles for Language Models inside Verification Harnesses}},
  author       = {Helwig, Mike},
  year         = {2026},
  doi          = {10.5281/zenodo.21892964},
  publisher    = {Zenodo},
}

@misc{dbb-cascade,
  title        = {{Deterministic by Default: A Decision Cascade that Bounds the LLM Judge for High-Velocity Deployment of AI-Generated Code}},
  author       = {Asher and Rajarajan},
  year         = {2026},
  doi          = {10.5281/zenodo.20842679},
  publisher    = {Zenodo},
}

@misc{verification-architectural-layer,
  title        = {{Verification as an Architectural Layer for LLM Agents: A V-Model Design, and a Pilot Study of Its Deterministic Core}},
  author       = {Afoud and Wu},
  year         = {2026},
  eprint       = {2609.31937},
  archivePrefix= {arXiv},
}

@misc{grounded-scaling,
  title        = {{Grounded Scaling: Why Agentic AI Needs Deterministic Environments}},
  author       = {Ding, Liang and Wang, Xintong},
  year         = {2026},
  eprint       = {2606.22495},
  archivePrefix= {arXiv},
}

@inproceedings{ragas,
  title        = {{RAGAS: Automated Evaluation of Retrieval Augmented Generation}},
  author       = {Es, Shahul and others},
  booktitle    = {European Chapter of the ACL (EACL)},
  year         = {2024},
  eprint       = {2309.15217},
  archivePrefix= {arXiv},
}

@inproceedings{dece,
  title        = {{Beyond Pointwise Scores: Decomposed Criteria-Based Evaluation of LLM Responses}},
  author       = {Yu and others},
  booktitle    = {Empirical Methods in Natural Language Processing (EMNLP), Industry Track},
  year         = {2025},
  eprint       = {2509.16093},
  archivePrefix= {arXiv},
}

@article{clever,
  title        = {{Clinical Large Language Model Evaluation by Expert Review (CLEVER): Framework Development and Validation}},
  author       = {Kocaman and others},
  journal      = {JMIR AI},
  year         = {2025},
}

@article{nmiss,
  title        = {{Addressing Hallucinations with RAG and NMISS in Italian Healthcare LLM Chatbots}},
  author       = {Priola, Maria Paola},
  journal      = {Data \& Knowledge Engineering},
  year         = {2025},
  eprint       = {2412.04235},
  archivePrefix= {arXiv},
}

@inproceedings{llm-as-judge,
  title        = {{Judging LLM-as-a-Judge with MT-Bench and Chatbot Arena}},
  author       = {Zheng, Lianmin and others},
  booktitle    = {Advances in Neural Information Processing Systems (NeurIPS)},
  year         = {2023},
}

@misc{agent-reliability,
  title        = {{Where Does Agent Reliability Come From? A Cross-Benchmark Decomposition of Verification Loops, Specialist Models, and Scaffolding in a Production Enterprise Agent}},
  author       = {Dastidar and Leni},
  year         = {2026},
  eprint       = {2607.17044},
  archivePrefix= {arXiv},
}

@inproceedings{citeguard,
  title        = {{CiteGuard: Faithful Citation Attribution for LLMs via Retrieval-Augmented Validation}},
  author       = {Choi and others},
  booktitle    = {Association for Computational Linguistics (ACL)},
  year         = {2026},
  eprint       = {2510.17853},
  archivePrefix= {arXiv},
}

@inproceedings{vericite,
  title        = {{VERICITE: Evaluating Sentence-Level Citation Faithfulness in Retrieval-Augmented Medical Question Answering}},
  author       = {Chu and Ma and Fuhr},
  booktitle    = {BioNLP at ACL},
  year         = {2026},
}

@inproceedings{persuading-the-judge,
  title        = {{Persuading the Judge: Adversarial Robustness and RAG Mitigation in LLM-Based Legal Citation Verification}},
  author       = {Shah and others},
  booktitle    = {Natural Legal Language Processing (NLLP)},
  year         = {2026},
}

@misc{convergent-hallucination,
  title        = {{Convergent Hallucination in Multi-LLM Consensus: A Two-Layer Guard with Empirical Evidence in UK/EU Regulated Domains}},
  author       = {Martins, Jaqueline},
  year         = {2026},
  doi          = {10.5281/zenodo.21314595},
  publisher    = {Zenodo},
}

@article{easl,
  title        = {{Guideline-enhanced large language models outperform physician-test takers on EASL Campus quizzes multiple choice questions}},
  author       = {Giuffr{\`e}, Mauro and Distefano, Alessia and Kresevic, Simone and Croc{\`e}, Lory Saveria and Shung, Dennis Legen},
  journal      = {JHEP Reports},
  year         = {2025},
}

@misc{healthbench,
  title        = {{HealthBench: Evaluating Large Language Models Towards Improved Human Health}},
  author       = {OpenAI},
  year         = {2025},
  eprint       = {2505.08775},
  archivePrefix= {arXiv},
}

@inproceedings{legalbench,
  title        = {{LegalBench: A Collaboratively Built Benchmark for Measuring Legal Reasoning in Large Language Models}},
  author       = {Guha, Neel and others},
  booktitle    = {Advances in Neural Information Processing Systems (NeurIPS) Datasets and Benchmarks Track},
  year         = {2023},
  eprint       = {2308.11462},
  archivePrefix= {arXiv},
}

@misc{when-citations-mislead,
  title        = {{When Citations Mislead? A Claim-Level Benchmark for Legal Hallucination Detection}},
  author       = {Demir, M. Mikail and Canbaz, M. Abdullah},
  year         = {2026},
  eprint       = {2610.10971},
  archivePrefix= {arXiv},
}

@misc{agentic-graphrag-kit,
  title        = {{Agentic GraphRAG Kit}},
  author       = {Leon, Marcel},
  howpublished = {\url{https://github.com/MarcelLeon/agentic-graphrag-kit}},
  year         = {2026},
}

@misc{memgraph-mcp,
  title        = {{Memgraph MCP server (mcp-memgraph)}},
  author       = {Memgraph},
  howpublished = {\url{https://memgraph.com}},
  year         = {2026},
}

@misc{neo4j-adk,
  title        = {{Neo4j + Google ADK (Agent Development Kit) GraphRAG integration}},
  author       = {Neo4j and Google},
  howpublished = {\url{https://neo4j.com}},
  year         = {2026},
}

@misc{jetbrains-kernel,
  title        = {{We Gave AI Agents a Live Jupyter Kernel in PyCharm}},
  author       = {JetBrains},
  howpublished = {\url{https://blog.jetbrains.com}},
  year         = {2026},
}

@misc{snowflake-cortex,
  title        = {{Snowflake Cortex Agents / Cortex Code Agent SDK / Notebooks}},
  author       = {Snowflake},
  howpublished = {\url{https://www.snowflake.com}},
  year         = {2026},
}

@misc{multi-engine-joint-state,
  title        = {{AI Data Analysis: A New Approach - Multi-engine Joint State Data Analysis}},
  author       = {Ye, Jianfeng},
  year         = {2026},
  eprint       = {2611.00807},
  archivePrefix= {arXiv},
  primaryClass = {cs.AI},
}

@book{graphrag-in-practice,
  title        = {{GraphRAG in Practice}},
  author       = {Ye, Jianfeng},
  publisher    = {Southeast University Press},
  year         = {2025},
  note         = {ISBN 978-7-5766-2283-6},
}

\end{document}